%% file: main.tex
\documentclass[pdflatex,iicol,sn-mathphys-num]{sn-jnl}

\usepackage{graphicx}%
\usepackage{amsmath,amssymb,amsfonts}%
\usepackage{amsthm}%
\usepackage{xcolor}%
\usepackage{booktabs}%
\usepackage{array}%
\usepackage{multirow}%

\theoremstyle{thmstylethree}%

\graphicspath{{figures/}}
\begin{document}

\title[A formal adjacent possible for learning systems]{Where learning can meet the new: a formal adjacent possible, tested on chaotic dynamics}

\author*[1]{\fnm{Alessandro} \sur{Londei}}\email{alessandro.londei@sony.com}
\author[2,4]{\fnm{Matteo} \sur{Benati}}\email{matteo.benati@uniroma1.it}
\author[1]{\fnm{Denise} \sur{Lanzieri}}\email{denise.lanzieri@sony.com}
\author[1,3,4,5]{\fnm{Vittorio} \sur{Loreto}}\email{vittorio.loreto@sony.com}
\affil*[1]{\orgname{Sony Computer Science Laboratories - Rome, Joint Initiative CREF-SONY, Centro Ricerche Enrico Fermi}, \orgaddress{\street{Via Panisperna 89/A}, \postcode{00184}, \city{Rome}, \country{Italy}}}
\affil[2]{\orgdiv{Department of Computer, Automatic and Management Engineering}, \orgname{Sapienza University}, \orgaddress{\street{Via Ariosto 25}, \city{Rome}, \country{Italy}}}
\affil[3]{\orgname{Centro Ricerche Enrico Fermi (CREF)}, \orgaddress{\street{Via Panisperna 89/A}, \postcode{00184}, \city{Rome}, \country{Italy}}}
\affil[4]{\orgdiv{Physics Department}, \orgname{Sapienza University of Rome}, \orgaddress{\street{Piazzale A. Moro 2}, \postcode{00185}, \city{Rome}, \country{Italy}}}
\affil[5]{\orgname{Complexity Science Hub}, \orgaddress{\street{Josefst\"adter Strasse 39}, \postcode{A 1080}, \city{Vienna}, \country{Austria}}}

\abstract{Kauffman's adjacent possible has so far mostly described how novelties arise. We define the adjacent possible of a learning system as the situations one step beyond its experience where imposing knowledge drawn from its own data makes it predict new data better than unaided, and test it on networks learning chaotic flows. The reach of that knowledge narrows where the flow stretches strongly over the prediction horizon. In the nearly linear regime of short-step maps, imposing the data's slopes just beyond the data lowers the loss in a nearby unseen region 4 to 12 times; on the data or far from them they give less, and wrong slopes harm. A ratio computed before any new data, from the visited region and the learner's state, orders the benefit on 181 conditions in four tests, three new; where measured, deciding by it obtained about 90\% of an oracle's benefit. When the law itself changes, the error is in the values, not the slopes, and preparation cannot remove that error. On a real double pendulum the estimated slopes beat those of persistence in every condition, though preparation gains little over the unaided learner; on real forecasting series a flat extension does as well.}


\maketitle

\input{sections/01_introduction}
\input{sections/02_definition}
\input{sections/03_width}
\input{sections/04_framework}
\input{sections/05_prepare}
\input{sections/06_changeoflaw}
\input{sections/08_decides}
\input{sections/09_real}
\input{sections/10_discussion}
\input{sections/11_conclusion}

\backmatter

\bmhead{Supplementary information}
Supplementary information is available online: S1 systems, parameters and weights; S2 real series; S3 additional results; S4 statistics and results against expectation; S5 additional controls; S6 robustness checks; S7 extended numbers for the main text; S8 chaotic trajectories and a learner that contains the old law; S9 the estimate before the change, the double pendulum, sampling step and higher dimension; S10 material moved from the main text; S11 pseudocode.

\section*{Declarations}

\begin{itemize}
\item Funding: No specific funding was received for this work.
\item Conflict of interest: A.L., D.L. and V.L. are employed by Sony Computer Science Laboratories. The authors declare no other competing interests.
\item Data availability: The synthetic data are generated by integrating the flows with the equations, parameters and integration steps given in Supplementary information S1. The real series are publicly available from their sources: the Electricity Transformer datasets~\cite{Zhou2021}, the Jena climate records~\cite{JenaClimate} and the Kelmarsh wind farm data~\cite{Kelmarsh2022}, and the double pendulum recordings~\cite{Myers2020data,Myers2020}, used under their respective terms. The numbers underlying the figures are available from the corresponding author on reasonable request.
\item Code availability: The code cannot be released for company policy reasons. The methods combine standard components (multilayer perceptrons trained online with Adam or stochastic gradient descent, fourth-order Runge--Kutta integration, least-squares fits and penalties on the input Jacobian of the network), and the main text with Supplementary information S1, S2 and S9 gives every setting needed to reimplement them; pseudocode for every procedure is given in S11.
\item Author contribution: A.L. and M.B. conceived the idea. A.L. developed the formal theory, designed and performed the experiments, and wrote the manuscript. M.B. and V.L. reviewed the manuscript and suggested improvements. D.L. reviewed the manuscript. All authors read and approved the final manuscript.
\end{itemize}

\bibliography{references}

\end{document}

%% file: sections/01_introduction.tex
\section{Introduction}\label{sec:intro}

Every model of a natural system is built from a partial sample of it. A physicist who fits an empirical law over a range of measurements, a forecaster trained on the years observed so far, a digital twin updated on what its sensors report: each knows the system only where it has been observed, while the system itself is richer than the data. We call such a model a \emph{learner}, and the region it has observed its \emph{experience}. When new data arrive from beyond that experience, the learner's error is decided by what it does where it has never been. Three questions follow. Where can a learner be ready for new data? Can it be made ready before they arrive, using only what it already knows? And when must it let go of what it knows, because it no longer holds? This paper gives a formal answer, borrowing a concept from the theory of innovation, and tests it on one class of learners: neural networks that learn a dynamical system online.

Neural networks learn chaotic dynamics with remarkable accuracy, reproducing attractors, Lyapunov spectra and long-term statistics~\cite{Pathak2018,Lu2018,Goring2024}. Two problems remain hard. The first is extrapolation: reconstructing an unseen attractor from a trained one is possible only in special conditions~\cite{Rohm2021}, learning global structure from local examples needs suitable training data~\cite{Kim2021}, and out-of-domain generalisation requires an inductive bias that the data alone do not provide~\cite{Goring2024}. The second is regime shifts: real systems cross tipping points~\cite{Scheffer2009}, sometimes because a parameter moves too fast for the system to follow~\cite{Ashwin2012}, and machine learning has been used to anticipate critical transitions and the dynamics after them~\cite{Kong2021,Patel2023}. Our question sits between the two: whether a learner that follows a system online can be prepared, before the new data arrive, for states it has never seen, and when it must instead release what it learned. Outside its experience a network's tangent dynamics (its Jacobian, which carries the local stretching) is left to the architecture, the initialisation and the optimisation. A preliminary study by some of us, Lyapunov Learning, showed that acting on the local dynamics of a network can speed up its re-adaptation~\cite{Benati2025}; what was missing is a principle that says where such action makes sense, what it should impose, and when it is bound to fail.

We take this principle from Kauffman's \emph{adjacent possible}, what is one step away from what already exists~\cite{Kauffman2000}. Its formalisations describe how novelties arise: the rhythm at which they appear~\cite{Tria2014}, the unvisited neighbours of what has been visited on a network~\cite{Iacopini2018}, the combinatorial growth of possibilities~\cite{Cortes2025}; in urn models they also predict it~\cite{Tria2014}. None is relative to what a learner knows. For a learner, one step away is not enough. We define the adjacent possible of a learning system as the set of situations one step beyond its experience where preparing it with what its own data say makes it more ready than it is on its own (Sect.~\ref{sec:definition}). To \emph{prepare} is to impose that knowledge beyond the data before the new data arrive; to \emph{release} is to switch the constraint off. The learner is compared with itself, prepared and as trained; the world enters only as the new data that judge it, and, afterwards, as the explanation of why preparation works where it does.

That explanation is physics. For a learned dynamics, a first-order expansion of the learner's error separates an error of values (order zero), which appears when the law that generates the data changes and which no preparation can remove, from an error of slopes (order one), which preparation can correct. This is the distinction between new inputs under the same relation and a change of the relation itself (covariate shift and concept drift~\cite{MorenoTorres2012,Gama2014}), here in a dynamical and local form, with opposite remedies: prepare, or release. How far the slopes learned on the experience remain valid is set by the dynamics, as the range of the linear regime is in the predictability of chaotic flows and weather~\cite{Lacarra1988,Nese1989,Gilmour2001}: it narrows where the flow stretches strongly over the prediction horizon.

The experiments are designed as tests of the definition rather than as a benchmark of a method: each varies one component (the place, the content, the time, the validity of what is imposed) and checks the outcome the definition predicts, including where it predicts failure. Most use one-step maps of flows integrated with a small step, nearly linear on the scale of a jump, where the slopes of the data are valid and the effect of the network can be isolated; longer horizons and longer jumps reach the nonlinear regime. The extension we impose is first order by design, the simplest knowledge a learner can extract. What a first-order expansion does not say, and what we measure, is where imposing it helps a given learner, which part of it matters, for how long, and how far the region extends.

\paragraph{Contributions.}
\begin{enumerate}
\item A formal definition of the adjacent possible of a learning system, stated from the learner's side, and its explicit form for learned dynamics through the decomposition of the error into values and slopes (Sect.~\ref{sec:definition}).
\item The reach of the knowledge extracted from the data, set by the dynamics: it narrows with the stretching accumulated over the prediction horizon, and extends with the order of the knowledge only as long as that order can be estimated (Sects.~\ref{sec:width}, \ref{sec:what} and~\ref{sec:reach}).
\item Causal tests of preparation on chaotic flows: it works best when imposed beyond the data out to where the new data arrive, less on the data and not far from them, with the slopes of the data and not with other slopes (Sect.~\ref{sec:prepare}).
\item Its boundaries, also tested: changes of law, experience that already covers the system, and the dependence on the learner (Sects.~\ref{sec:changeoflaw}, \ref{sec:decides} and~\ref{sec:discussion}; Supplementary information, S8), with a rule for practice: prepare, release on arrival, and test whether what was learned still holds.
\item An estimate computed before the new data arrive, from the calm data and the trained network only, that orders the benefit of preparation on 181 conditions in four successive tests, three of them on conditions never used before (Sect.~\ref{sec:decides}).
\item Tests on real data: 32 forecasting targets from four sources, not used to set the weight, with controls that separate the effect of the slopes from that of constraining the learner, and a physical double pendulum, where the map is far from the identity (Sect.~\ref{sec:real}).
\end{enumerate}

\paragraph{Position.} Two literatures already ask where a trained model can be trusted. The applicability domain of predictive models delimits the region, around the training set, where predictions are considered reliable~\cite{Netzeva2005,Jaworska2005,Sahigara2012}, and out-of-distribution detection flags inputs unlike the training data~\cite{Yang2024}. Both are defined by distance from the data and are used to refuse or flag a prediction; the adjacent possible of a learner is judged against what the learner would do on its own, and it is used to act before the new data arrive and to decide when to release what was imposed. The closest work regularised the Jacobian of a learned dynamics along system trajectories towards a locally estimated linear model, in practice at points perturbed by small Gaussian noise around the data~\cite{BaggeCarlson2018}; we reproduce that placement (perturbations of 0.1 running standard deviations of the data, the same affine target), use the same target as a probe of the definition, and show that what matters is how far it is imposed: it helps much less on the data or near them than where the new data will arrive (Sect.~\ref{sec:where}). What is new is a criterion relative to the learner that combines known ingredients (Sect.~\ref{sec:discussion}), and the causal tests of where, what, when and until when.

%% file: sections/02_definition.tex
\section{The adjacent possible of a learner}\label{sec:definition}

\subsection{A general definition}\label{sec:def-general}

A learner $M_\theta$ is any model trained on data from a set $\mathcal S$ of situations, its experience: states, inputs or configurations, depending on the domain. Inside $\mathcal S$ the data constrain it; outside, what it does is whatever training and architecture leave there.

Three ingredients are needed. The first is an \emph{elementary step} $G$: a rule that takes a set of situations and returns all those reachable from it in at most one step, the set itself included; the step can be a small displacement in phase space, a recombination of known parts, the addition of one element. Following the set-theoretic form of Iacopini et al.~\cite{Iacopini2018}, the situations one step beyond the experience are those reached and not yet experienced, $G(\mathcal S)\setminus\mathcal S$. The second is the error of the learner, as trained, at a new situation $x$ when the new data arrive,
\begin{equation}
\varepsilon_0(x) = \big\| y(x) - M_\theta(x) \big\| ,
\label{eq:eps0}
\end{equation}
where $y(x)$ is the value the new data show. The third is a \emph{knowledge} $K_{\mathcal S}$ extracted from the same data the learner has seen, for instance the local slopes of the relation between inputs and outputs, and the error $\varepsilon(K_{\mathcal S}, x)$ of the learner once it has been prepared with that knowledge, that is, once the knowledge has been carried to $x$ and used there (for learned dynamics, Eq.~\eqref{eq:LS}). The learner and its knowledge come from the same data: the comparison is not between knowing and not knowing, but between knowledge made explicit and the learner's spontaneous generalisation. We define the \emph{valid adjacent possible} of the learner as
\begin{equation}
\mathrm{AP}^*(\mathcal S) = \big\{ x \in G(\mathcal S)\setminus\mathcal S : \varepsilon(K_{\mathcal S}, x) < \gamma\,\varepsilon_0(x) \big\} .
\label{eq:apstar}
\end{equation}
A situation belongs to it when it is one step beyond the experience (\emph{adjacency}), when the prepared learner still predicts well there (\emph{validity}), and when it predicts better than the learner as trained (\emph{relativity}), by a margin $\gamma \le 1$ ($\gamma < 1$ demands a clear improvement; in the experiments we use $\gamma = 1$, the plain comparison). Validity enters Eq.~\eqref{eq:apstar} through $\varepsilon(K_{\mathcal S}, x)$: knowledge that no longer holds at $x$ loses the comparison unless the learner errs even more; for learned dynamics it becomes an explicit tolerance (Eq.~\eqref{eq:apdyn}). Where $x \in \mathrm{AP}^*$, preparing the learner with its knowledge is worthwhile; outside, the knowledge offers no advantage, although preparation may still help by regularising the learner beyond its data (Sect.~\ref{sec:real}). The same situation can belong to the valid adjacent possible of a learner that extrapolates poorly and not to that of one that extrapolates well, in the spirit of Kauffman's notion, where what is adjacent depends on what already exists.

Earlier formalisations correspond to the first requirement alone~\cite{Iacopini2018,Cortes2025}. Nothing in Eq.~\eqref{eq:apstar} requires smooth maps: the step, the knowledge and the errors are specific to each domain, and an instance where the step is the recombination of known parts is the subject of companion work~\cite{Londei2024}. The set $\mathrm{AP}^*$ depends on the chosen knowledge, so membership guarantees by construction that the prepared learner $L_{\mathcal S}$ of Eq.~\eqref{eq:LS} does better; a learner trained with the constraint can gain also outside it. Taking the union over richer extractions of the same experience (for instance adding the curvature) can only enlarge the set where some preparation helps, even though at a single situation a higher-order extrapolation can be worse. No extraction of the experience, at any order, reaches a change of law, which alters the values at the visited states themselves.

\subsection{The form for learned dynamics}\label{sec:def-dynamics}

For a learned dynamics, $\mathcal S$ is the set of states the learner has visited, the learner predicts the next state, $M_\theta = F_{\rm net}$, and $G$ is a displacement in phase space of bounded size, the scale of the novelties one wants to prepare for (a choice, not a property of the system): the states one step beyond the experience form the \emph{adjacent shell} around the visited region (in the experiments, 1.5 to 5 running standard deviations of the data from a data point, and 4 to 6 after a jump; Sect.~\ref{sec:framework}).

To explain where preparation works, the world must enter, through two laws: $F$, the law that generated the data seen so far, $y(x_s) = F(x_s)$ on $\mathcal S$; and $\tilde F$, the law that generates the new data, $y(x) = \tilde F(x)$. If the law has not changed and only a new region is reached, $\tilde F = F$; after a change of paradigm, for instance a parameter of the flow, $\tilde F \neq F$.

The knowledge $K_{\mathcal S}$ consists of the slopes $A_{\mathcal S}$ of an affine fit of the data on $\mathcal S$, an estimate of the Jacobian $J$ of $F$ made from the learner's own data. A single fit suffices when $\mathcal S$ is small compared with the scale on which the slopes of $F$ vary; on a whole attractor it becomes a family of local fits (Supplementary information, S8). Preparing the learner means setting its slopes in the shell to $A_{\mathcal S}$ while it keeps its own values; at a point $x = x_s + \delta$, with $x_s$ the nearest visited state, the prepared learner predicts
\begin{equation}
\begin{aligned}
L_{\mathcal S}(x) &= F_{\rm net}(x_s) + A_{\mathcal S}\,\delta , \\
\varepsilon(K_{\mathcal S}, x) &= \big\| \tilde F(x) - L_{\mathcal S}(x) \big\| .
\end{aligned}
\label{eq:LS}
\end{equation}

Expanding the truth around $x_s$ and using $F_{\rm net}(x_s) \approx F(x_s)$, which holds after training, the error of the prepared learner is, to first order in $\delta$,
\begin{equation}
\begin{aligned}
\tilde F(x) - L_{\mathcal S}(x) \approx{}& \underbrace{\big[\tilde F(x_s) - F(x_s)\big]}_{\text{order zero: values}} \\
&+ \underbrace{\big[\tilde J(x_s) - A_{\mathcal S}\big]\,\delta}_{\text{order one: slopes}} ,
\end{aligned}
\label{eq:orders}
\end{equation}
with $\tilde J$ the Jacobian of $\tilde F$, and the same expansion of the learner as trained gives $\tilde F(x) - F_{\rm net}(x) \approx [\tilde F(x_s) - F(x_s)] + [\tilde J(x_s) - J_{\rm net}(x_s)]\,\delta$. Since $A_{\mathcal S}$ is a fit over the whole of $\mathcal S$, it differs from $J(x_s)$ by about the curvature times the radius of $\mathcal S$, and this part of the second bracket does not vanish even when the law is unchanged. The first bracket is an error of values at the known states; it vanishes when the law is unchanged and not when it changes, and no knowledge of slopes can repair it. The second is an error of slopes multiplied by the distance. When the law is unchanged, the two errors reduce to
\begin{equation}
\begin{aligned}
\varepsilon_0(x) &\approx \big\| [J_{\rm net}(x_s) - J(x_s)]\,\delta \big\| , \\
\varepsilon(K_{\mathcal S}, x) &\approx \big\| [A_{\mathcal S} - J(x_s)]\,\delta \big\| ,
\end{aligned}
\label{eq:slopes}
\end{equation}
and the condition of Eq.~\eqref{eq:apstar} reads, with the Jacobians taken along the step from $x_s$ to $x$: the slopes suggested by the data are closer to the true ones than the slopes the learner gave itself. Farther away the law bends, the neglected second-order terms grow and the condition fails. The Jacobians are averages along that step (Supplementary information, Eqs. S1 and S2), where the network's slopes are no longer fixed by data; at $x_s$ itself the trained network, which fits the data there, would trivially win. Averaged over the directions of the step, Eq.~\eqref{eq:slopes} compares Frobenius norms (Supplementary information, S10); throughout, $\|\cdot\|$ is the Euclidean norm for vectors and $\|\cdot\|_F$ the Frobenius norm for matrices. Where the learner's error is dominated by its slopes, Eq.~\eqref{eq:apstar} is therefore replaced by the surrogate
\begin{equation}
\begin{aligned}
\mathrm{AP}^*(\mathcal S) \simeq \Big\{ & x \in G(\mathcal S)\setminus\mathcal S : \\
& \|\tilde F(x_s) - F(x_s)\| \le \varepsilon_{\rm val}, \\
& \frac{\|\tilde J(x) - A_{\mathcal S}\|_F}{\|\tilde J(x) - J_{\rm net}(x)\|_F} < \gamma \Big\} ,
\end{aligned}
\label{eq:apdyn}
\end{equation}
with $\varepsilon_{\rm val}$ a formal tolerance on the order-zero term: the experiments fix no value for it. Eq.~\eqref{eq:apdyn} compares slopes at $x$, where the new data are judged, rather than at $x_s$ as in Eq.~\eqref{eq:slopes}, and is a heuristic surrogate of Eq.~\eqref{eq:apstar}, not a consequence of it: the passage rests on an assumption on the profile of the slope error along the step (Supplementary information, S10). Its quality can be measured. On the 280 runs where the definition is computed as written (Sect.~\ref{sec:prepare}), the surrogate, with the true slopes and the network's own slopes in the arrival region, agrees with the membership of that region in 207 of 220 runs under the same law, and in only 28 of 60 after a change of law, where it cannot see the error of values; its logarithm orders the margin $\ln(\varepsilon_0/\varepsilon)$ with rank correlation $-0.81$ (Supplementary information, S6).

A one-dimensional example shows the two terms at work. Let $F(x) = x^2$, known around $x_s$ through its value $x_s^2$ and slope $2x_s$. Under the same law, at $x = x_s + \delta$ the linear extension predicts $x_s^2 + 2x_s\delta$ while the truth is $x_s^2 + 2x_s\delta + \delta^2$: the error $\delta^2$ is small in the near shell and grows with $\delta$. If instead the law becomes $\tilde F(x) = x^2 + c$, the slopes are unchanged but the extension errs by $c$ already at $\delta = 0$: the state is adjacent but not valid, and no information about slopes can help, because the slopes the learner knows are exactly right.

Before a shift the learner does not know $\tilde F$, so $\mathrm{AP}^*$ is a criterion judged after the fact: membership is decided on arrival, from the residual of the known fit on the new data, which contains both brackets of Eq.~\eqref{eq:orders}: prepare the shell under the hypothesis that the knowledge is valid, and release the preparation when the hypothesis fails (Sect.~\ref{sec:release}). In the synthetic experiments we also compute membership from the true map, as an analysis tool, summarised over the \emph{arrival region} (the region where the new data arrive) by the \emph{slope change of the whole map},
\begin{equation}
\nu_{\rm map} = \frac{\|\tilde A - A_{\mathcal S}\|_F}{\|A_{\mathcal S}\|_F} ,
\label{eq:numap}
\end{equation}
with $\tilde A$ the slopes of the same affine fit of $\tilde F$ on the arrival region; a small $\nu_{\rm map}$ means that the known slopes remain valid. For the map of a flow $\dot x = f(x)$ integrated with a small step $h$, $A_{\mathcal S} \approx I + h\,Df$, with $Df$ the Jacobian of $f$ and $I$ the identity, is dominated by the identity, so $\nu_{\rm map}$ is small even when the dynamical part $Df$ changes much; this is intended, since it is the whole map that the learner predicts.

\begin{figure*}[t]
\centering
\includegraphics[width=\textwidth]{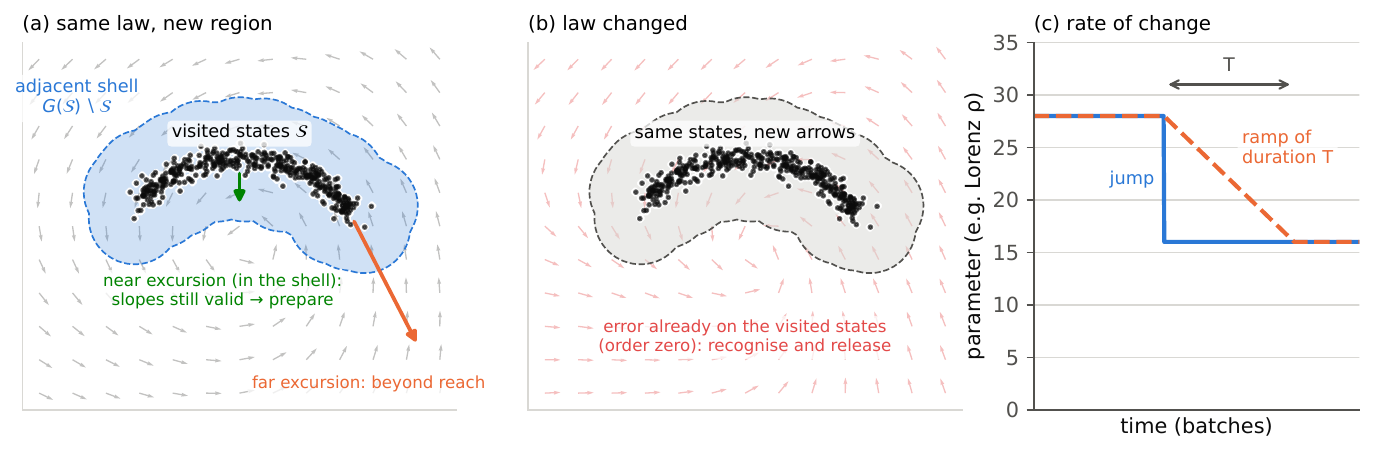}
\caption{The adjacent possible of a learned dynamics. Arrows: the law, as the displacement of each state in one step. (a) Same law, new region: the visited states $\mathcal S$ (dots), the adjacent shell (blue band), a near excursion inside the shell, where the slopes learned on $\mathcal S$ are still valid and the learner can be prepared, and a far excursion beyond reach. (b) Law changed: the states are the same but the law (red arrows) is different everywhere, including on $\mathcal S$, so the error is of order zero and the right response is to recognise the change and release the preparation. (c) Rate of change: each shift arrives as a jump or as a ramp of duration $T$.}
\label{fig:schematic}
\end{figure*}

A shift can bring the data to an unvisited region under the same law, or change the law itself (Fig.~\ref{fig:schematic}); Sect.~\ref{sec:framework} lists the shifts we study. Chaotic flows are a natural testbed: the map and its Jacobian are known at every state, so the errors of Eq.~\eqref{eq:apstar} can be measured rather than guessed.

%% file: sections/03_width.tex
\section{How far first-order knowledge reaches}\label{sec:width}

Equation~\eqref{eq:slopes} says that the valid adjacent possible ends where the law stops being linear on the scale of the step. How far that is depends on the dynamics, and it can be seen directly. Let $\Phi_H$ be the map over the prediction horizon $H$, the state reached after a time $H$, and $D\Phi_H$ its Jacobian, the exact slopes. Moving from a state $x$ by a distance $\eta$ along a unit direction $u$, the linear prediction with the exact slopes misses the part of the move due to curvature; with $\Delta(\eta) = \Phi_H(x+\eta u) - \Phi_H(x)$ the true move, we define the width in the direction $u$ as the largest displacement within which this part stays below 10\% of the move,
\begin{equation}
\begin{aligned}
w(x,u) = \max\big\{ w :\ & \|\Delta(\eta) - \eta\,D\Phi_H(x)\,u\| \\
& \le 0.1\,\|\Delta(\eta)\|\ \ \forall \eta \le w \big\},
\end{aligned}
\label{eq:width}
\end{equation}
and the width $w(x)$ as the median of $w(x,u)$ over 12 random directions. Since the slopes are exact, $w(x)$ is the analogue of the validity part of Eq.~\eqref{eq:apstar} with a tolerance relative to the move, evaluated with the best possible first-order knowledge: how far knowledge of the slopes can reach, whatever the learner. It sets the distance over which first-order knowledge stays accurate; it is not a bound on $\mathrm{AP}^*$, which compares with the learner: a learner that extrapolates badly can gain from slopes accurate to less than 10\%, and one that extrapolates well may gain nothing inside $w(x)$ (relativity, Sect.~\ref{sec:decides}). The threshold of 10\% sets the scale, not the ordering of states (Supplementary information, S6).

\begin{figure}[t]
\centering
\includegraphics[width=\columnwidth]{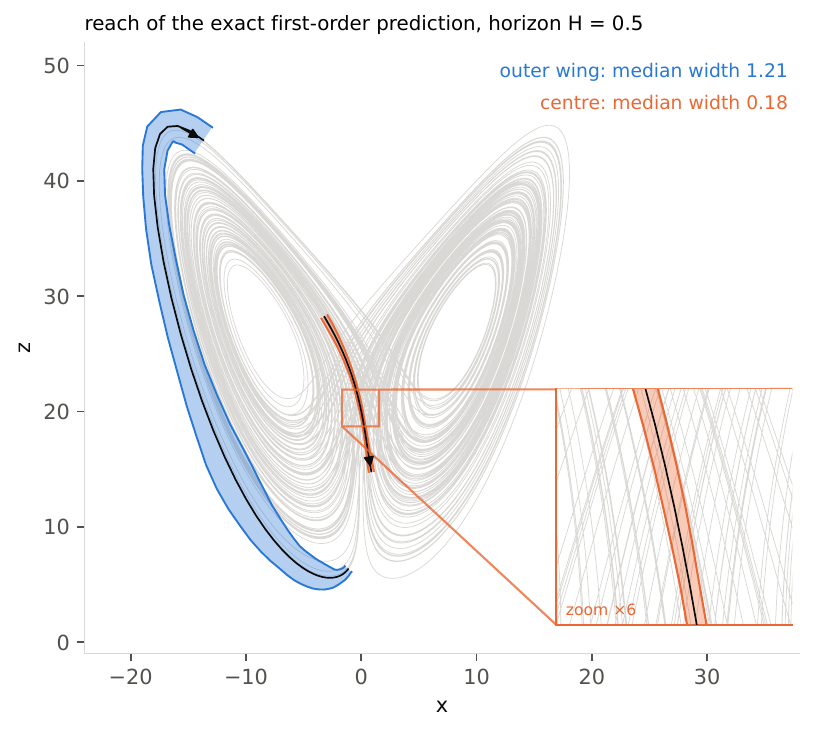}
\caption{Reach of the exact first-order prediction on the Lorenz attractor ($\rho = 28$, projection on the $x$--$z$ plane), for the prediction horizon $H = 0.5$. Grey: the attractor. Blue: a stretch on the outer arc of a wing; orange: a stretch crossing the centre between the wings (arrows: direction of motion); the inset magnifies a portion of the central stretch. Bands: at each point, the width of Eq.~\eqref{eq:width}, computed with the exact local slopes (median over 12 directions). The two stretches are examples chosen at the extremes; the medians in the legend are along the two stretches drawn, while over the whole attractor they are 1.19 (wings) and 0.33 (centre). Widths in the units of the Lorenz state.}
\label{fig:apwidth}
\end{figure}

On the Lorenz attractor (Fig.~\ref{fig:apwidth}, $H = 0.5$) it is wide on the wings, where nearby trajectories wind together, and narrower in the centre, where trajectories are split between the two wings (medians 1.19 and 0.33 over the whole attractor), and it follows the stretching accumulated over the horizon, the largest singular value $\sigma_{\max}$ of $D\Phi_H$ (rank correlation $-0.85$). Exact second derivatives widen it 3.2 to 3.5 times (Supplementary information, S5), and the wider set follows the stretching just as closely: the law of the width holds order by order, and only its scale changes. Whether the benefit of preparation follows the same variation is tested in Sect.~\ref{sec:reach}.

%% file: sections/04_framework.tex
\section{Experimental framework}\label{sec:framework}

\paragraph{Settings.} In the \emph{local protocol} (Sects.~\ref{sec:prepare}, \ref{sec:changeoflaw}, \ref{sec:decides}) a network learns online the one-step map of a three-dimensional flow. One map advances the flow by one \emph{map step}, made of fourth-order Runge--Kutta steps: a single step of 0.005 for Lorenz and of 0.05 for R\"ossler unless stated; Lorenz at map step 0.05 uses ten sub-steps of 0.005. Each batch contains 50 states drawn uniformly in a ball of radius 1 in phase space, in the units of the flow coordinates (the attractor size $\ell$, the mean standard deviation of its coordinates, is 8.5 for Lorenz and 4.3 for R\"ossler), and their images. This region, as seen from an ensemble of trajectories, transients or a system driven by dynamical noise, is the experience $\mathcal S$ of the learner, the visited (or calm) region. After a calm phase of 4000 batches the data move in one of two ways: to a ball of radius 1 at distance 3, in a random direction per seed, at once (a \emph{jump}) or over $T$ batches (a \emph{ramp}); or uniformly into the region between radius 1 and 4 around the centre of the visited ball (an \emph{excursion}). Where the new data arrive is the \emph{arrival region}. The two moves give different benefits for the same constraint, so each number below states which it refers to. Besides moves to an unvisited region under the same law, we change the law at the jump, with a parameter change without bifurcation (R\"ossler with $c$ from 5.7 to 25, which stays chaotic) or through one (Lorenz with $\rho$ from 28 to 8, where the attractor is replaced by a stable fixed point); the new law applies to all later data.

\paragraph{Learners.} The network (four hidden layers of 50 tanh units, Adam) is either \emph{direct}, predicting the next state, or \emph{residual}, predicting the increment, $F_{\rm net}(x) = x + g(x)$, which extrapolates far better by construction and is our main learner. The second learner is deliberate: the valid adjacent possible is defined relative to the learner, so the same condition must be tested on a learner that extrapolates well and on one that extrapolates poorly. The direct network is the learner of the first test of Sect.~\ref{sec:prepare}, of Sects.~\ref{sec:when}, \ref{sec:reach}, \ref{sec:forwhom} and~\ref{sec:decides} (unless marked) and of the Lorenz-96 test; the residual network of everything else. Table~\ref{tab:protocols} gives learner and optimiser (Adam, or stochastic gradient descent, SGD, where many conditions are swept) for each protocol, and each number states whether it follows a jump or an excursion.

\paragraph{Probe points.} The affine fit is computed on the first 1000 points; then at each batch one \emph{probe point} $x_0$ is drawn by displacing a data point in a random direction by 1.5 to 5 times $s$, the running standard deviation of the data ($s \approx 0.45$): this is the adjacent shell, used after an excursion. After a jump the probe points lie farther out, 4 to 6 $s$ from a data point (the `band at radius 4', in units of $s$). The weight of each probe is chosen on three separate seeds and then held fixed, except in the 8 direct-network conditions of Sect.~\ref{sec:forwhom}, where it is the best on the evaluation seeds (S1). Table~\ref{tab:protocols} summarises the protocols; all weights and the diverged runs are in the Supplementary information (S1). Table~\ref{tab:tests} lists the tests and their outcomes; the text gives one reference number per result, the others are in the Supplementary information (S6, S7).

\paragraph{Probes.} To vary where the tangent dynamics is shaped, what is imposed and when, we use loss terms evaluated at the probe points, which act only on the Jacobian $J_{\rm net}(x_0)$ (Table~\ref{tab:probes}). They are instruments to test the definition, not proposed algorithms. \emph{Tangent Extension} (TE) imposes the slopes $A_{\mathcal S}$ of an affine least-squares fit of the early data,
\begin{equation}
\mathcal L_{\rm TE} = \|J_{\rm net}(x_0) - A_{\mathcal S}\|_F^2 ,
\label{eq:te}
\end{equation}
the target of Bagge Carlson et al.~\cite{BaggeCarlson2018}, whose placement we vary; in its refitted variant (rTE) the fit is recomputed online. We call this fit the \emph{prior}: TE imposes it as target, and the constrained learner is \emph{prepared}. \emph{Calibrated Steepness Anchoring} (CSA) imposes only the largest singular value of $J_{\rm net}(x_0)$, pulled to that of $A_{\mathcal S}$: one number of the tangent map instead of all of it, the quantity targeted by Lyapunov Learning~\cite{Benati2025}. \emph{Self-Continuation} (SC) continues the network's own slopes outwards, with the Jacobian of the network at the data point from which $x_0$ was displaced as target; it uses no external fit. \emph{Osculating Extension} (OE) imposes the slopes of a quadratic fit, the linearisation plus curvature. Finally, as a control with the same points and weights, \emph{Zero Correction} (ZC) imposes the slopes of \emph{persistence}, the predictor $F(x) = x$: for a residual network it pulls the Jacobian of the correction $g$ to zero.

\begin{table}[t]
\caption{The probes: each acts only on the slopes of the network at points around the data.}
\label{tab:probes}
\footnotesize
\begin{tabular}{@{}>{\raggedright\arraybackslash}p{0.09\columnwidth}>{\raggedright\arraybackslash}p{0.42\columnwidth}>{\raggedright\arraybackslash}p{0.37\columnwidth}@{}}
\toprule
probe & target of the slopes & content \\
\midrule
TE & affine fit of the early data & linearisation \\
rTE & affine fit, refitted online & linearisation \\
CSA & largest stretching of the fit & stretching only \\
SC & network's own slopes & linearisation, no fit \\
OE & quadratic fit & linearisation and curvature \\
ZC & persistence & control \\
\botrule
\end{tabular}
\end{table}

\paragraph{Measured quantities.} Readiness is measured by the \emph{readiness loss} $\mathcal R$, the mean one-step loss of the network over the first $N = 50$ batches after the change (the lower $\mathcal R$, the readier the learner),
\begin{equation}
\mathcal R = \frac{1}{N}\sum_{b=1}^{N} \big\langle \|F_{\rm net}(x) - \tilde F(x)\|^2 \big\rangle_{x \in B_b} ,
\label{eq:readiness}
\end{equation}
each term computed before the network is updated on batch $B_b$, so that it is a genuine prediction error; for a ramp of duration $T$ the sum runs over the $T + N$ batches from the start of the change. Two quantities are measured before any new data, on 200 states of the arrival region at the end of the calm phase. The \emph{Jacobian error} $E_J = \operatorname{median}_x \|J_{\rm net}(x) - \tilde J(x)\|_F / \|\tilde J(x)\|_F$ measures the slopes only (order one in Eq.~\eqref{eq:orders}). The \emph{error at arrival} $E_0 = \langle \|F_{\rm net}(x) - \tilde F(x)\|^2\rangle_x$, the mean of the squared error $\varepsilon_0^2$ of Eq.~\eqref{eq:eps0}, measures values and slopes together; it is computed for the unconstrained and for the constrained network alike. The \emph{benefit} of a constraint is $\ln(\mathcal R_{0}/\mathcal R_{\rm c})$, with $\mathcal R_0$ the readiness loss of the unconstrained network, $\mathcal R_{\rm c}$ that of the constrained one and the natural logarithm, unless a caption names another error: positive means that it helps, and a benefit of 0.5 means a loss lower by a factor $e^{0.5}$. Every condition uses ten seeds; we report medians and, as the measure of reliability, the number of seeds that improve (benefit above 0), with 95\% bootstrap intervals of the medians of the main results in the Supplementary information (S7); a run that diverges is never dropped: it counts as not improved and enters the medians with its error. A condition is \emph{helped} when its median benefit is above 0 and \emph{clearly helped} above 0.5, the cut used in the classifications by stretching and by validity (Sects.~\ref{sec:reach} and~\ref{sec:decides}). The evidence rests on the seed counts of each condition (10 of 10 seeds improved corresponds to a one-sided sign test $p = 0.001$) and on the ordering of the benefit across conditions; the classification tests (not the rank correlations) reported with a $p$-value in the main text (Sects.~\ref{sec:reach}, \ref{sec:decides} and~\ref{sec:real}) are few, and after a Holm correction over them none is below 0.05, so the classification results are descriptive. Exploratory analyses are not corrected for multiple comparisons; all conditions run are reported, here or in the Supplementary information.

\begin{table*}[t]
\caption{The protocols. Distances in the units of the flow coordinates; $\ell$: size of the attractor (mean standard deviation of its coordinates; 8.5 for Lorenz, 4.3 for R\"ossler); $s$: running standard deviation of the data. The identifiers P1 to P7 are used in the text and captions. Weights in the Supplementary information (S1).}
\label{tab:protocols}
\footnotesize
\setlength{\tabcolsep}{4pt}
\begin{tabular}{@{}>{\raggedright\arraybackslash}p{0.03\textwidth}>{\raggedright\arraybackslash}p{0.1\textwidth}>{\raggedright\arraybackslash}p{0.05\textwidth}>{\raggedright\arraybackslash}p{0.14\textwidth}>{\raggedright\arraybackslash}p{0.19\textwidth}>{\raggedright\arraybackslash}p{0.14\textwidth}>{\raggedright\arraybackslash}p{0.13\textwidth}>{\raggedright\arraybackslash}p{0.09\textwidth}@{}}
\toprule
ID & protocol & sect. & experience & new data & probe points & learner & horizon \\
\midrule
P1 & local, jump (main) & 5, 6, 7 & ball of radius 1 ($0.12\,\ell$ on Lorenz, $0.23\,\ell$ on R\"ossler) & ball of radius 1 at distance 3 (up to 24), at once or over $T$ batches & band at radius 4 (4 to 6 $s$) & residual, Adam (direct for comparison) & one map step \\
P2 & local, excursion & 5 & ball of radius 1, as above & uniform between radius 1 and 4 & adjacent shell (1.5 to 5 $s$) & residual, Adam (direct for comparison) & one map step \\
P3 & six flows & 5.5, 7 & ball of radius $0.12\,\ell$ & ball at distance $0.36\,\ell$ & band at radius 4 & direct, SGD & 1, 30, 100 steps (40, 50, 60, 75 in Sect.~7) \\
P4 & new conditions & 7 & as six flows & as six flows; law unchanged or changed by 5 or 20\% & band at radius 4 & residual, SGD & 1, 3 steps \\
P5 & trajectories & S8 & whole attractor, or last 400 steps of one trajectory & the trajectory itself & adjacent shell & direct, Adam & one map step \\
P6 & real series & 8 & first month, last 64 samples & points outside the range seen & adjacent shell & residual (persistence + correction), Adam & one sample \\
P7 & double pendulum & 8 & one energy band of one trial & a higher band of another trial & on the torus of the states & residual or direct, Adam & 20 ms \\
\botrule
\end{tabular}
\end{table*}

\begin{table*}[t]
\caption{The tests of the definition. Benefit: $\ln$ of the ratio between the readiness loss without and with the constraint (positive: it helps).}
\label{tab:tests}
\footnotesize
\begin{tabular}{@{}>{\raggedright\arraybackslash}p{0.25\textwidth}>{\raggedright\arraybackslash}p{0.25\textwidth}>{\raggedright\arraybackslash}p{0.34\textwidth}>{\raggedright\arraybackslash}p{0.06\textwidth}@{}}
\toprule
the definition predicts & test & result & sect. \\
\midrule
reach narrows with the local stretching over the horizon & six flows, three horizons; ten regions of one attractor at a fixed horizon & benefit ordered by the stretching (rank $-0.94$ at fixed horizon); the threshold depends on the condition & 5.5 \\
the loss after a move is an error of slopes & Jacobian error before the shift vs $\mathcal R$, 290 runs (excursion) & rank correlation 0.89 (Lorenz), 0.85 (R\"ossler) & 5.1 \\
the margin of Eq.~\eqref{eq:apstar} orders the benefit & definition computed as written, 280 runs & rank correlation 0.72 over 20 groups & 5.1 \\
act beyond the data, where the new data will arrive & same target on the data, around them, beyond them, far & beyond the data $+1.50$, on the data $+0.33$ (excursion); reach, not shape, decides & 5.2 \\
the content matters & slopes of persistence; degraded slopes & persistence $-1.27$ (excursion), every seed worse; benefit falls with the degradation & 5.3, 7 \\
the whole linearisation, not one number & largest stretching only vs all slopes & $+0.73$ vs $+2.46$ (jump) & 5.3 \\
higher orders extend the reach where estimable & quadratic vs affine fit, growing jumps, noise & up to $+1.69$ more without noise (jumps); harms with noise & 5.3 \\
prepare for changes faster than the learner & ramps of growing duration & benefit falls with the duration in 18 of 18 conditions & 5.4 \\
a change of law is an error of values & error at arrival, law unchanged or changed & $E_0$ 7.6 times lower if unchanged, unchanged if changed & 6.1 \\
validity is relative to the learner & same change of law, two networks & helps one network and not the other & 6.2, 7 \\
release on arrival & release rules after a jump & $+2.46 \to +3.08$ (jump), rule without oracle as good (equivalent for a jump) & 6.3 \\
nothing to prepare when the experience covers the dynamics & whole attractor, online trajectory & no gain & S8 \\
where preparation pays can be estimated before the change & ratio of slope errors from calm data and network, four tests, 181 conditions & rank correlation $-0.86$ to $-0.72$; sign only at the extremes; about 90\% of an oracle's benefit & 7 \\
the slopes of the data help on real series & 32 forecasting targets & 31 of 32 helped, but flat extension as good & 8 \\
slopes matter where the map is far from the identity & real double pendulum, 60 conditions, two networks & estimated slopes better than persistence in 120 of 120 & 8 \\
\botrule
\end{tabular}
\end{table*}

%% file: sections/05_prepare.tex
\section{Preparing the adjacent possible: where, what and when}\label{sec:prepare}

\subsection{Readiness is an error of slopes}

\begin{figure*}[t]
\centering
\includegraphics[width=0.49\textwidth]{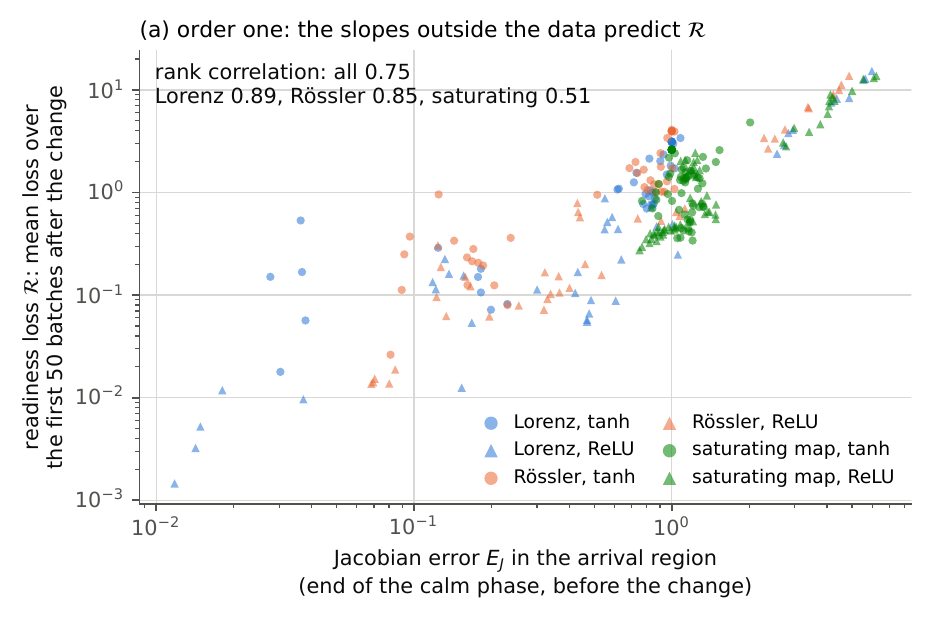}\hfill
\includegraphics[width=0.49\textwidth]{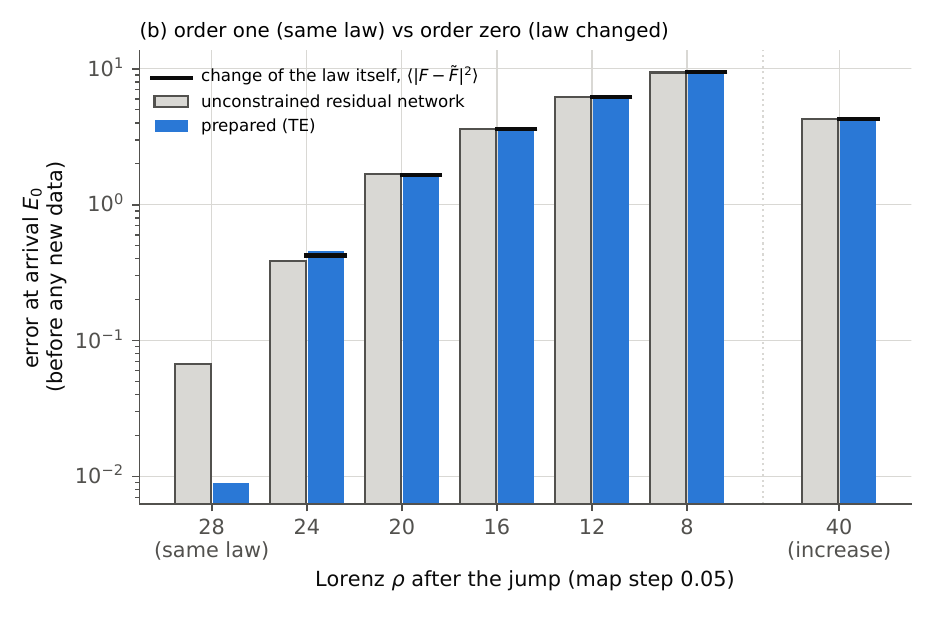}
\caption{Order one and order zero. (a) Protocol P2, direct network: Jacobian error $E_J$ in the arrival region at the end of the calm phase vs readiness loss $\mathcal R$ (Eq.~\eqref{eq:readiness}); 290 runs of the excursion protocol; the saturating map is sloped in the visited ball and flat beyond it. (b) Protocol P1: error at arrival $E_0$, before any new data, of the residual network without and with preparation (TE in the band at radius 4); Lorenz at map step 0.05, jump 3, median over 10 seeds. Black marks: mean squared difference between the old and the new law on the same states, which both networks match: they extend the old law faithfully.}
\label{fig:orders}
\end{figure*}

If the loss after a shift is governed by the order-one term of Eq.~\eqref{eq:orders}, the Jacobian error measured before the shift should predict the readiness loss $\mathcal R$ after it. It does: on 290 runs of the excursion protocol (direct network; three maps, two activations, four training variants) the rank correlation is 0.89 on Lorenz and 0.85 on R\"ossler (Fig.~\ref{fig:orders}a; 0.75 pooled with the saturating map, Supplementary information, S4). Under the same law, the error after a move is an error of slopes.

The definition can also be computed as written: at the end of the calm phase we compare, on the arrival region, the residual network as trained with the prepared learner $L_{\mathcal S}$ of Eq.~\eqref{eq:LS}, in 280 runs forming 20 groups (flow, law, jump), including changes of law and long jumps. The margin $\ln(\varepsilon_0/\varepsilon)$ orders the benefit of TE across groups (rank correlation 0.72). Membership says less: all 20 groups improved in median, even the one outside $\mathrm{AP}^*$ (a change of law); over runs, TE helped in 94\% of those inside and 60\% of those outside (Supplementary information, S6 and S7). Outside, the old slopes lose at arrival, yet the constrained learner adapts faster (Sect.~\ref{sec:changeoflaw}).

\subsection{Where to act}\label{sec:where}

\begin{figure*}[t]
\centering
\includegraphics[width=\textwidth]{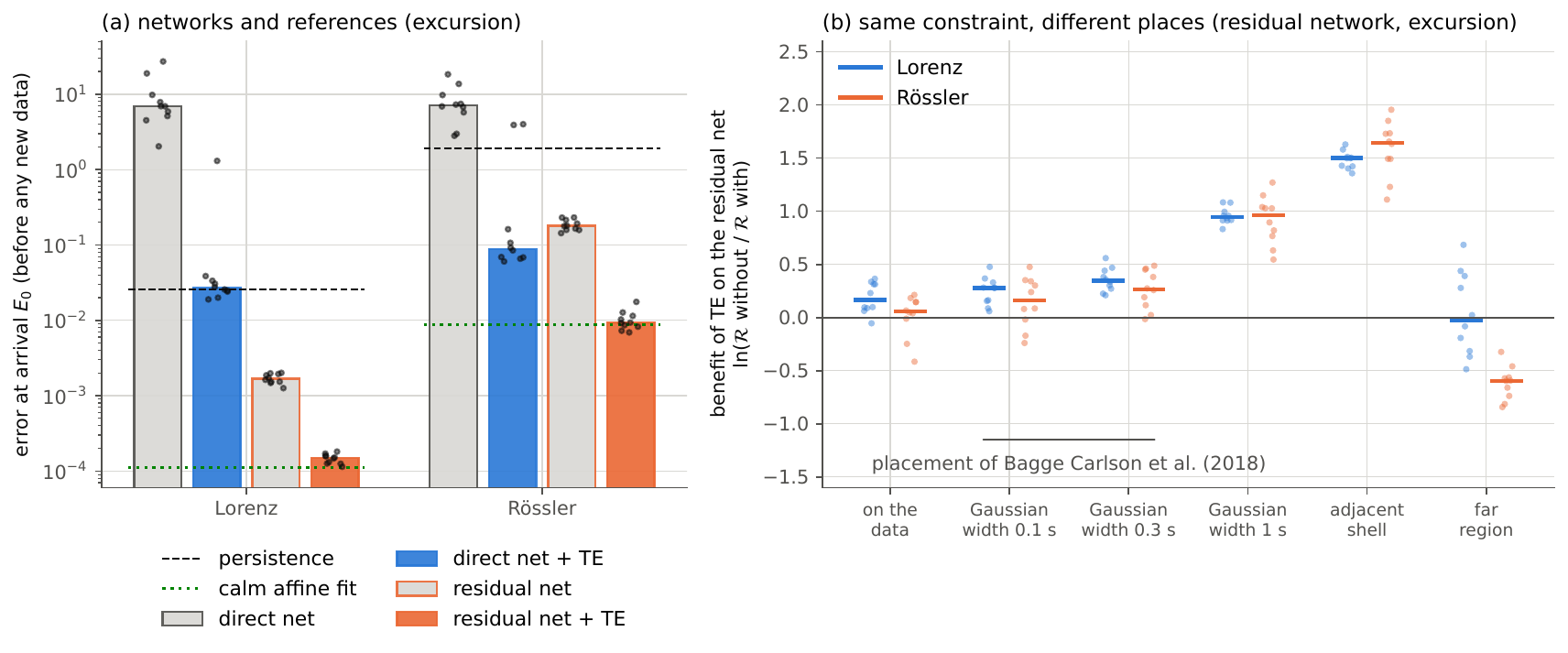}
\caption{Where to act (protocol P2). (a) Error at arrival $E_0$ after an excursion: references without a network (dashed: persistence; dotted: affine fit of the calm region, the target of TE) and two networks, direct and residual (Adam), each without constraint and with TE in the adjacent shell; bars = medians, dots = seeds. (b) Benefit of TE on the residual network after an excursion, for different placements of the same target: on the data, Gaussian perturbations of the data of width 0.1, 0.3 and 1 $s$ (the placement of Bagge Carlson et al.), adjacent shell, far region; each placement at its weight chosen on separate seeds (equal weights in the text; Supplementary information, S6).}
\label{fig:where}
\end{figure*}

A large benefit can mean an effective constraint or a weak learner, so we first compare the learners with two references that involve no network, persistence and the affine fit of the calm region used directly as a predictor (Fig.~\ref{fig:where}a). After an excursion the direct network extrapolates far worse than persistence; the residual network far better, and TE in the adjacent shell brings its error at arrival to the level of the affine fit, lowering $\mathcal R$ 4.5 times on Lorenz and 5 times on R\"ossler (benefit $+1.50$ and $+1.64$, 10 of 10 seeds).

The place decides (Fig.~\ref{fig:where}b). After an excursion, with the same weight for every placement, the slopes imposed on the data give at most $+0.33$ on Lorenz, against $+1.50$ in the adjacent shell; a far region does nothing or harms. Gaussian perturbations of the data, the placement of Bagge Carlson et al.~\cite{BaggeCarlson2018}, help less than the shell when narrow, and as much when widened to reach the distance of the new data: what matters is reach, not shape. Reach is necessary but not sufficient: an oracle that imposes the slopes exactly where the system will arrive does somewhat better for a near excursion, but harms for a far one ($-1.03$ on Lorenz, every seed worse), where the linearisation is no longer valid. After a jump of 3 the order is the same (band $+2.46$ and $+1.92$ on Lorenz and R\"ossler, Gaussian perturbations $+2.11$ and $+1.73$, data $+1.44$ and $+0.73$), with smaller margins; at small weights the Gaussian perturbations can beat the band, and widened they give up to $+2.67$ and $+2.69$. The band need not match the jump either: kept at radius 4 while the jump ranges from 1.5 to 9, it helps in every seed (Lorenz $+3.29$ to $+0.72$, R\"ossler $+1.94$ to $+1.28$; Supplementary information, S6).

\subsection{What to impose}\label{sec:what}

\begin{figure*}[t]
\centering
\includegraphics[width=0.78\textwidth]{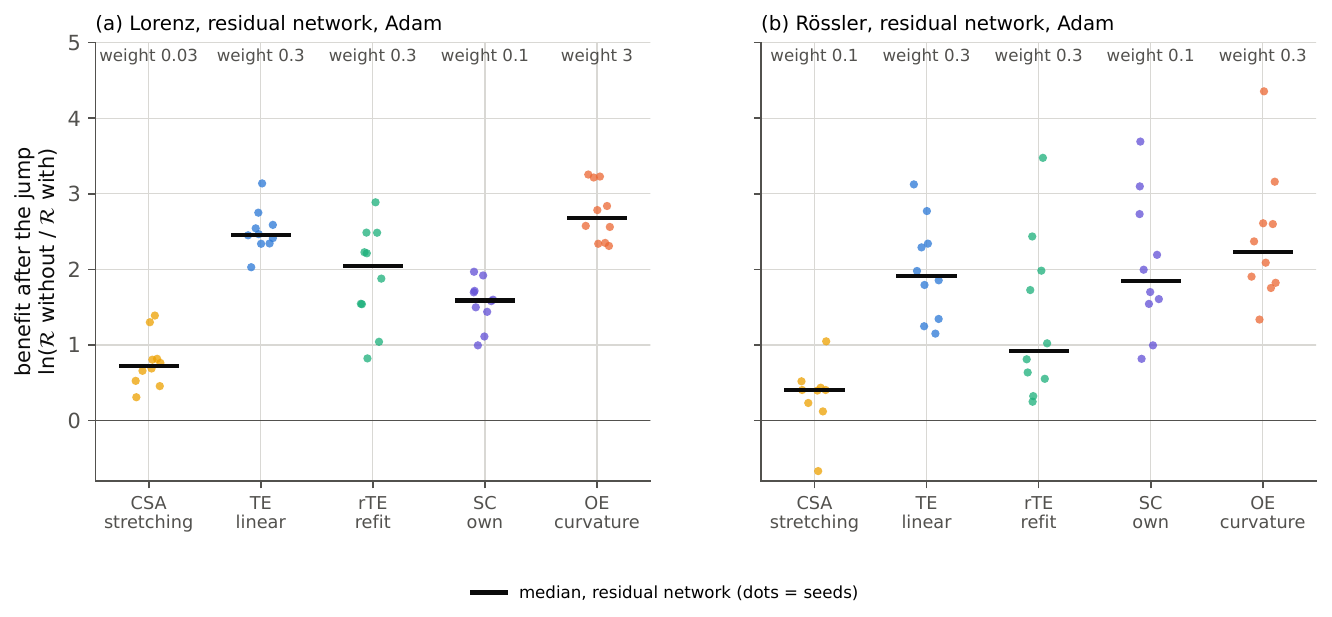}
\caption{What to impose (protocol P1). Benefit per seed after the jump, same law, residual network (Adam), probe points in the band at radius 4, for stretching only (CSA), linearisation (TE fixed, rTE refitted, SC continuing the network's own slopes) and linearisation plus curvature (OE); (a) Lorenz, (b) R\"ossler. Horizontal lines = medians over 10 seeds; the weight of each probe above its column.}
\label{fig:what}
\end{figure*}

The probes form a hierarchy of knowledge about the tangent map (Fig.~\ref{fig:what}). Imposing one number of it, the largest stretching (CSA), prepares little ($+0.73$ on Lorenz against $+2.46$ for TE after a jump, which lowers the loss 11.7 times): knowing how much the dynamics stretches, without knowing in which directions, is not enough. Any reasonable estimate of the whole linearisation does (TE, rTE and SC, 10 of 10 seeds on both systems), and at the jump of this protocol curvature (OE) adds little.

The content matters, not only the presence of a constraint: imposing at the same points the slopes of persistence (ZC) makes the residual network worse in every seed ($-1.27$ on Lorenz, against $+1.50$ for TE). Where the true slopes are not those of persistence, a wrong tangent map is worse than none.

Higher-order knowledge extends the reach where it can be estimated: with growing jumps the benefit of TE falls while the slopes of a quadratic fit (OE) keep it, an advantage of up to $+1.69$ in 10 of 10 seeds, but with 2\% observation noise the estimated curvature harms (Supplementary information, S10). Each order adds reach and costs variance: the useful order is set by the data available.

\subsection{When to act}\label{sec:when}

\begin{figure*}[t]
\centering
\includegraphics[width=0.74\textwidth]{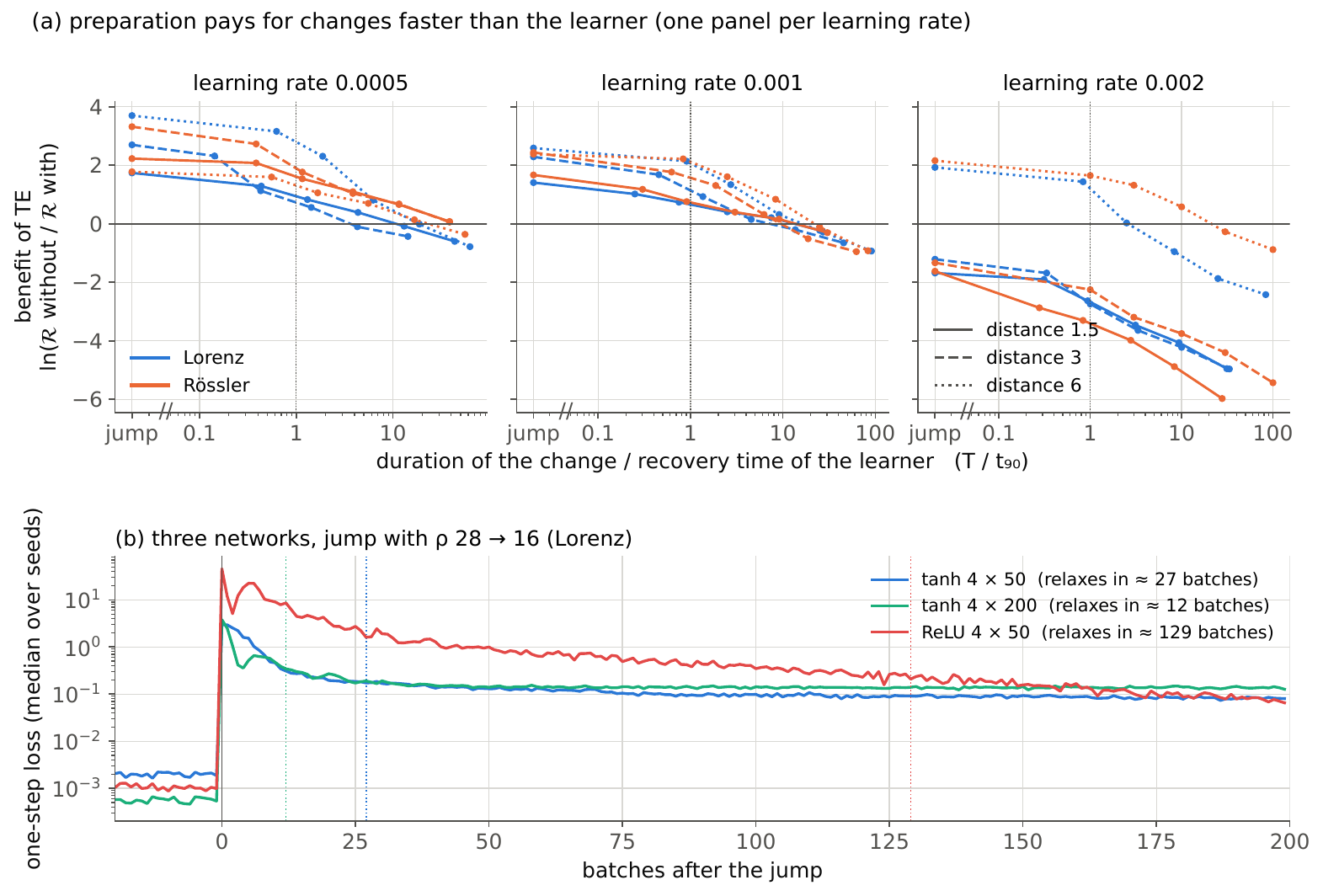}
\caption{When to act (protocol P1, direct network). (a) Benefit of TE vs the duration $T$ of the change divided by the recovery time $t_{90}$ of the unconstrained learner (batches needed to recover 90\% of the excess error after a jump), 18 conditions: Lorenz and R\"ossler (colours), three distances of the change (line styles), one panel per learning rate; the benefit falls with $T$ in all of them. (b) Loss after a jump with a change of law (Lorenz at map step 0.05, $\rho$ from 28 to 16) for three networks (four layers of 50 tanh units, of 200 tanh units, of 50 ReLU units), median over 10 seeds; dotted vertical lines: time each network takes to relax on its own.}
\label{fig:when}
\end{figure*}

From here to the end of this section the learner is the direct network, because the tests sweep many conditions; with ramps, the residual network gives the same ordering (S7). A constraint beyond the data prepares the network for a jump; a slow drift is different, because the learner sees the new region a little at a time and can follow it. Varying the duration $T$ of a linear ramp (two systems, three learning rates, three distances: 18 conditions), the benefit of TE falls monotonically with $T$ in all 18 (Fig.~\ref{fig:when}a), also over a fixed window of 200 batches (rank correlations $-0.54$ to $-1.00$), and changes sign in 12. With the largest learning rate and the shorter jumps TE harms even for a jump: the learner adapts fast enough on its own. (In Fig.~\ref{fig:when}a the duration is divided by the recovery time $t_{90}$ of the unconstrained learner, the number of batches it needs to recover 90\% of the excess error after a jump.) A wide network that relaxes on its own in a few batches gains almost nothing, a ReLU network that relaxes slowly gains a lot (Fig.~\ref{fig:when}b). Preparation has a price in the calm phase: the error before the change rises by a median factor of 7 on the direct network (7 and 27 times on the residual network, on Lorenz and R\"ossler), but stays about a hundred times below the error the jump brings (Supplementary information, S6). Two time scales compete, the duration of the change and the relaxation of the learner, as in rate-induced tipping~\cite{Ashwin2012} with the learner as the tracking system; the trade-off between the speed of a drift and the learning rate is classical in online learning~\cite{Biehl1993}. The region should be prepared when changes are expected to be fast compared with the learner, and released when the change comes (Sect.~\ref{sec:release}).

\subsection{How far preparation reaches: the local stretching}\label{sec:reach}

\begin{figure*}[t]
\centering
\includegraphics[width=0.9\textwidth]{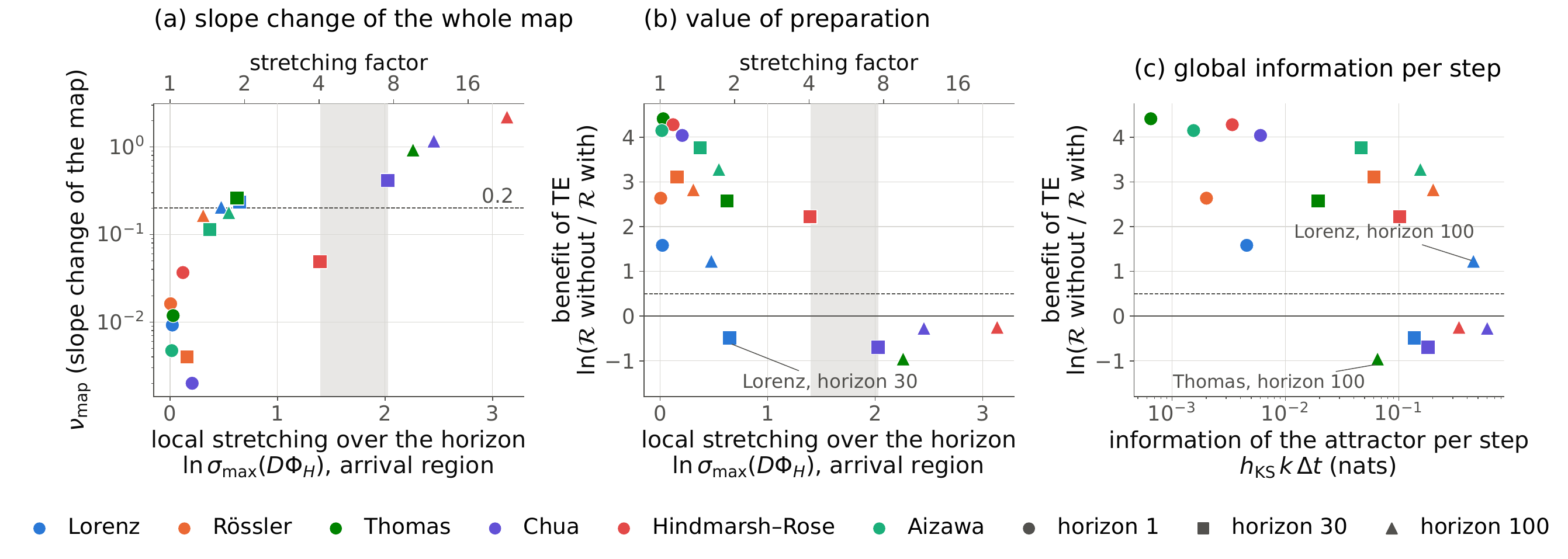}
\caption{The valid adjacent possible narrows with the stretching accumulated over the prediction horizon (protocol P3). Six flows (colours) at three horizons $k$, in integration steps (markers). Horizontal axis: logarithm of the largest singular value of $D\Phi_H$ in the arrival region, that is, the local finite-time Lyapunov exponent times the horizon (top axis: the stretching factor). (a) Slope change of the whole map, $\nu_{\rm map}$ (small: the known slopes remain valid; dashed: 0.2; Chua at horizon 1, with $\nu_{\rm map}$ below $10^{-3}$, is drawn at the lower edge). (b) Benefit of preparation, direct network (dashed: 0.5, the benefit above which a condition is called clearly helped). The grey band marks the stretching between 1.4 and 2.0 that separates 17 of 18 conditions. Labelled: Lorenz at horizon 30, the one condition on the wrong side, where the first optimisation steps after the jump overshoot and dominate the mean (Supplementary information, S6). (c) Benefit vs the information produced by the whole attractor in one map, $h_{\rm KS}\,k\,\Delta t$, with $h_{\rm KS}$ the Kolmogorov--Sinai entropy per unit time (in nats): it orders the benefit but separates the conditions worse than the local stretching. Labelled: Thomas at horizon 100 (little information, strong local stretching, not helped) and Lorenz at horizon 100 (more information, helped).}
\label{fig:stretch}
\end{figure*}

The width of Sect.~\ref{sec:width} is set by the stretching accumulated over the horizon; does the same quantity organise what a learner can be prepared for? We repeated the core experiment of this section on six three-dimensional flows of different form: Lorenz and R\"ossler (quadratic), Thomas (trigonometric), Chua (piecewise linear, not smooth), Hindmarsh--Rose (cubic) and Aizawa (polynomial with cubic terms). The experience is a ball of radius $0.12\,\ell$ around a point of each attractor, with $\ell$ the size of the attractor (mean standard deviation of its coordinates), the new data arrive after a jump of length $0.36\,\ell$, and the network, here direct and trained with SGD, learns the map $\Phi_H$ over $k = 1$, 30 or 100 integration steps of length $\Delta t$ (horizon $H = k\,\Delta t$). In the arrival region we measured the stretching $\ln\sigma_{\max}(D\Phi_H)$, the logarithm of the largest singular value of the Jacobian of this map, which is the local finite-time Lyapunov exponent multiplied by the horizon. It orders the slope change of the whole map, $\nu_{\rm map}$ of Eq.~\eqref{eq:numap} (rank correlation $+0.86$, expected, since both measure how nonlinear the map is over the region), and the benefit of preparation ($-0.72$); a single threshold between 1.4 and 2.0, a stretching by a factor of about 4 to 7, separates the conditions clearly helped by preparation (benefit above 0.5) from the others in 17 of 18 (Fig.~\ref{fig:stretch}). The threshold is read off the same conditions; chosen on five flows and applied to the sixth it classifies 15 of 18, against 13 for the trivial rule ``preparation always helps'' (exact McNemar test, $p \ge 0.25$ whatever the discordant pairs; S6; horizon in time does as well, 15 of 18). On these flows stretching and horizon go together. Of the 12 conditions where preparation harms (benefit at most 0, here and at a fixed horizon, below), in 8 the affine fit is already worse than the network on the visited region itself, so the prior is invalid before any jump; in the other 4 it is not, and the failure comes from beyond the data (Supplementary information, S6).

Two alternatives do worse. The local exponent alone orders nothing: Chua at horizon 1 has the largest of all but stretches little over a single step. The information the whole attractor produces per step, the Kolmogorov--Sinai entropy times the horizon, orders the benefit but separates fewer conditions (Fig.~\ref{fig:stretch}c): an attractor that produces little information on average can stretch strongly where the system arrives. The valid adjacent possible is local and set by the dynamics over the horizon the learner must predict; for the one-step map of a flow with a small step the stretching is close to zero and the criterion reduces to the curvature of the map.

\emph{At a fixed horizon.} With the horizon fixed and the visited region placed at ten points of the Lorenz attractor of growing stretching (direct network, as in Fig.~\ref{fig:stretch}), the benefit falls with the stretching in the arrival region (rank correlation $-0.94$), from $+1.93$ to harm (Supplementary information, S6). The ordering is set by the local dynamics, not by the horizon alone; preparation stops helping near a stretching of 0.7, lower than across the six flows, so the threshold depends on the condition.

%% file: sections/06_changeoflaw.tex
\section{Change of law: recognise and release}\label{sec:changeoflaw}

\subsection{Order zero}

When the law that generates the new data changes, the definition predicts that the error moves from the slopes to the values, so that preparation stops lowering the error at arrival. On the Lorenz map with map step 0.05, TE lowers the error at arrival $E_0$ (a squared error) of the residual network 7.6 times when the law is unchanged (10 of 10 seeds) and not at all when $\rho$ changes (Fig.~\ref{fig:orders}b). In the Lorenz equations $\rho$ enters only $\dot y = x(\rho - z) - y$, so a change of $\rho$ shifts the image of every state, including the visited ones. A network that extends the old law faithfully has an error at arrival equal to the difference between the two laws (black marks in Fig.~\ref{fig:orders}b), and this is what both networks do, prepared or not. Preparation fails here precisely because it does its job: it makes the extension of the old law more accurate, and the old law is no longer true. The error at arrival is not the whole of readiness, which also counts how fast the learner adapts: after a short jump with a changed law on R\"ossler TE still gains in every seed, although the old slopes are no better than the learner's own: part of the benefit comes from shaping the learner beyond its data (Sect.~\ref{sec:real}). A hybrid learner that contains the calm affine fit, frozen, plus a learned correction pays exactly this order-zero error: it is the best learner while the law is unchanged, and worse than the residual network in 10 of 10 seeds after $\rho$ changes from 28 to 8 (Supplementary information, S8).

\subsection{How much the map changes, and for whom}\label{sec:forwhom}

Validity is relative to the learner, and the clearest way to see it is to change the learner. On the direct network at the map steps of the main protocol (weights here chosen on the evaluation seeds, S1), TE still prepared Lorenz after $\rho$ changed from 28 to 8 ($+1.80$, against $+2.29$ with the law unchanged), but barely R\"ossler after $c$ changed from 5.7 to 25 ($+0.23$ against $+2.44$). The difference is the integration step, not the fate of the chaos: at step 0.005 the Lorenz one-step map is about 95\% identity and the slopes learned before the change remain valid for the whole map ($\nu_{\rm map} = 0.06$), while at step 0.05 the R\"ossler map changes much more ($\nu_{\rm map} = 0.41$); swapping the steps swaps the outcomes (Supplementary information, Fig.~S2). The same change also depends on the learner: on the residual network, which already extrapolates well, TE no longer prepares Lorenz after the same change ($+0.03$). The same changed law lies inside the valid adjacent possible of one learner and outside that of the other, as the relativity condition requires. On R\"ossler the residual network gains more than the direct one ($+0.44$ against $+0.23$), though neither is clearly helped: which learner gains more depends on the system (Supplementary information, S6, S7).

\subsection{Recognise and release}\label{sec:release}

When the law changes, the prior imposed beyond the data becomes wrong; kept together with a memory of the old law, it slows the learning of the new one (Supplementary information, S3). A \emph{Validity Switch} applies the affine fit that provides the target to each incoming batch and switches the constraint off when its residual exceeds 100 times its running mean (threshold set on separate seeds). The switch tests the prior on the data, not the learner; on the direct network, after large changes of law, it fires at the batch of the change in every run and never before; it misses small changes in which the old slopes remain nearly valid, where releasing matters least, while a generic surprise signal on the loss raises false alarms.

Releasing helps even when the law is unchanged, because the shape imposed during the calm phase persists in the weights: on the residual network, releasing at the jump raises the benefit from $+2.46$ to $+3.08$ on Lorenz. Releasing when more than half of a batch lies outside the support of the inputs seen so far does as well as releasing at the known time; for a jump this rule is equivalent to the oracle by construction, and excursions and slow drifts, which would trip it gradually, were not tested. After a change of law no release rule changes the outcome, as the order-zero error predicts (Supplementary information, S6). Together these results give a rule, \emph{Prepare-and-Release}: impose TE beyond the data during the calm phase; release it at every arrival in new territory; keep testing the residual of the affine fit, which says whether the old slopes still hold.

%% file: sections/08_decides.tex
\section{What decides the benefit}\label{sec:decides}

Across the synthetic settings one quantity orders the outcome: the validity, in the region the system reaches, of the slopes acquired on the visited states, relative to the learner. Most of these conditions were run on the direct network (Sects.~\ref{sec:reach} and~\ref{sec:forwhom}), which is the learner of this section unless stated otherwise.

\begin{figure*}[t]
\centering
\includegraphics[width=\textwidth]{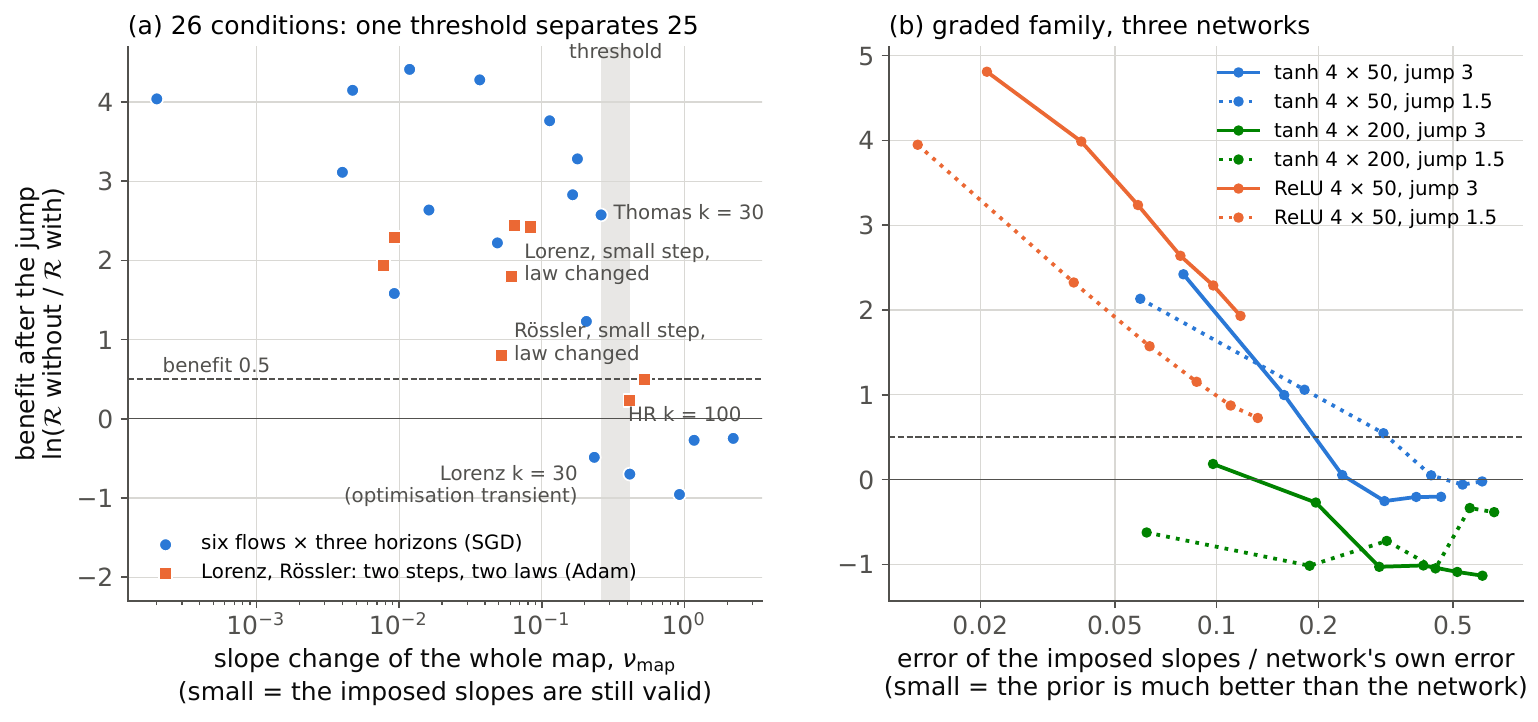}
\caption{What decides the benefit of preparation (benefit after the jump, $\ln(\mathcal R$ without$/\mathcal R$ with$)$; dashed line: the benefit of 0.5 used to call a condition clearly helped). (a) 26 conditions: six flows at three horizons (circles, protocol P3, direct network, SGD) and Lorenz and R\"ossler at two integration steps with the law unchanged or changed (squares, protocol P1, direct network, Adam; weights chosen on the evaluation seeds, S1). Horizontal axis: $\nu_{\rm map}$, the relative change of the slopes of the map between the calm region and the region of arrival. Grey band: the range in which a single threshold separates clearly helped conditions from the others. In the point labels, $k$ is the horizon in integration steps and HR stands for Hindmarsh--Rose. (b) Graded family, protocol P1, direct networks: Lorenz at map step 0.05 with $\rho$ changed at the jump from 28 to values down to 8, two jump sizes (solid, dotted), three networks (colours). Horizontal axis: error of the imposed slopes divided by the network's own Jacobian error in the arrival region.}
\label{fig:validity}
\end{figure*}

\paragraph{Validity of the slopes.} Pooling the 18 conditions of the six flows (Sect.~\ref{sec:reach}) with the 8 of Sect.~\ref{sec:forwhom} gives 26 conditions. All 17 with $\nu_{\rm map}$ below 0.2 are clearly helped by preparation (benefit above 0.5), none of the 6 above 0.4 is, and a single threshold between 0.26 and 0.41 separates 25 of the 26 (Fig.~\ref{fig:validity}a). The threshold is read off the same conditions, and the classification beats the trivial prediction ``preparation always helps'' only modestly (Supplementary information, S7); the stronger evidence is the ordering of the benefit by $\nu_{\rm map}$, which the trivial prediction cannot give. On 60 new conditions (residual network, protocol P4), a rule fixed in advance on the two requirements of the definition (valid slopes, $\nu_{\rm map} < 0.3$, and a prior that errs at arrival, measured after the fact, less than 0.61 times the learner) told clearly helped conditions from the others in 50, against 46 for `always clearly helped' (exact McNemar test, $p \ge 0.06$ whatever the discordant pairs; S6); none was harmed.

\paragraph{The causal test.} If preparation works because the imposed slopes are valid, degrading them on purpose, with the law unchanged, must remove the benefit in proportion. Adding to the slopes Gaussian noise of growing norm, the benefit of TE on the residual network falls monotonically on both systems and becomes harm (on R\"ossler from $+1.92$ to $-4.31$ at noise three times the norm of the slopes; Supplementary information, S7). What prepares the learner is the validity of the imposed slopes, not the presence of a constraint.

\paragraph{The learner's side.} $\nu_{\rm map}$ alone ignores the learner, and the definition says it should not. On the direct network the error of the prior divided by the network's own Jacobian error in the arrival region separates the 26 conditions without exception; on a graded family of changes of law (Fig.~\ref{fig:validity}b) the benefit decreases with this ratio within each network, but the threshold moves between networks. These ratios use the true slopes in the arrival region, so they explain the outcome after the fact.

\begin{figure}[t]
\centering
\includegraphics[width=\columnwidth]{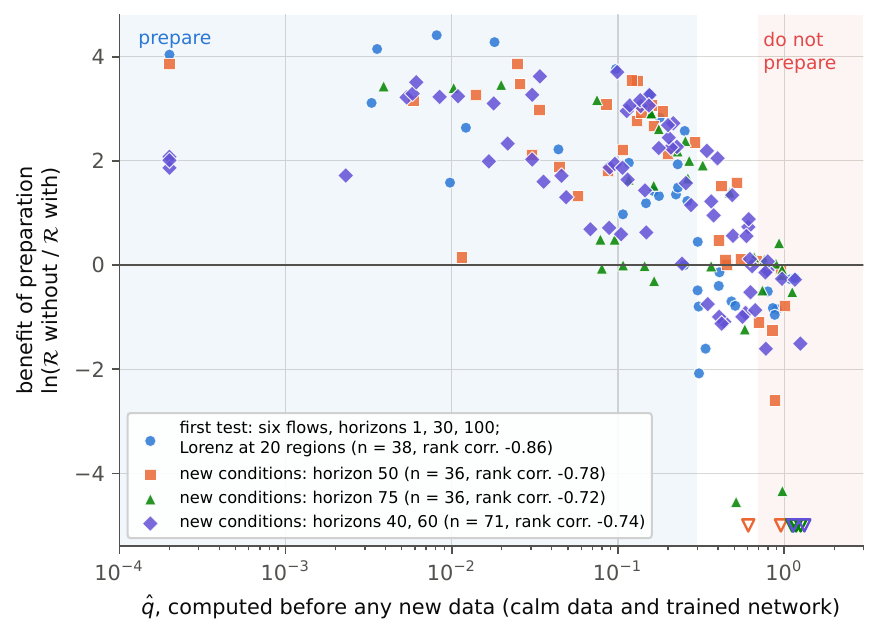}
\caption{The benefit of preparation against $\hat q$, computed at the end of the calm phase from a fresh sample of the calm region and the trained network only (protocol P3, direct network, jump, ten seeds per condition, medians). Four successive tests; the last three use horizons and regions of the attractors never used before. Shaded: $\hat q < 0.3$ and $\hat q > 0.7$, the ranges read off the first two tests in which the sign was reliable. Open triangles: benefits below $-5$, drawn at $-5$.}
\label{fig:exante}
\end{figure}

\paragraph{An estimate before the change.} The same comparison can be made before any new data arrive, replacing the unknown true slopes by those, $J_Q$, of a quadratic fit of a fresh sample of the calm region, a second-order judge of first-order knowledge: in the band where TE acts, $\hat q = \operatorname{median}_x \|J_Q(x) - A_{\mathcal S}\|_F / \|J_Q(x) - J_{\rm net}(x)\|_F$, the error of the prior relative to that of the learner, as the definition prescribes. Over four successive tests (direct network, jump; 181 conditions; the first test used six flows at three horizons and ten Lorenz regions, the next three new horizons and new regions), $\hat q$ orders the benefit with rank correlations $-0.86$, $-0.78$, $-0.72$ and $-0.74$ ($p < 10^{-5}$ in each; Fig.~\ref{fig:exante}), nearly as well as the same ratio with the true slopes and better than the validity of the slopes alone. Its sign is reliable only at the extremes: below 0.3, 101 of 106 conditions were helped; above 0.7, 29 of 33 were harmed; between them about half were helped, also with the true slopes, so the undecided zone belongs to the quantity, not to its estimate, and there the stakes are small (median absolute benefit 0.8, against 2.3 below 0.3).

Fixed on the first two tests, the rule `prepare below 0.3, not above 0.7' was right in 23 of the 30 conditions it decided in the third test (short of the 0.85 set in advance) and in 51 of 52 in the fourth. Preparing only below 0.3 realised about 90\% of the mean benefit of an oracle that knows the outcome (0.94 against 1.06, and 1.35 against 1.50), against $-0.30$ and $+0.94$ for always preparing: a large gain when harmful conditions are common, not a significant one when they are rare ($p = 0.17$ in the fourth test; Supplementary information, S9). The estimate orders where preparation pays, before the change, from the learner's own data.

%% file: sections/09_real.tex
\section{Real series}\label{sec:real}

The synthetic tests isolate the slopes because the map is known; on a real series only the forecast error can be measured, so we asked a narrower question: does preparing the shell lower the error of an online forecaster when the data move outside the range seen so far, and why? The learner, a residual network (persistence plus a learned correction), forecasts the next value from the last six samples of all variables and is updated online on the last 64 samples, each point being forecast before it is learned. A point is \emph{new} (out of support) when any input lies outside the range of all inputs seen before it (inputs are standardised on the first month and then kept fixed); the measure is the error on new points, and the benefit the $\ln$ of its ratio without and with the constraint. TE imposes in the shell the slopes of a linear regression fitted on the first month.

\begin{figure*}[t]
\centering
\includegraphics[width=\textwidth]{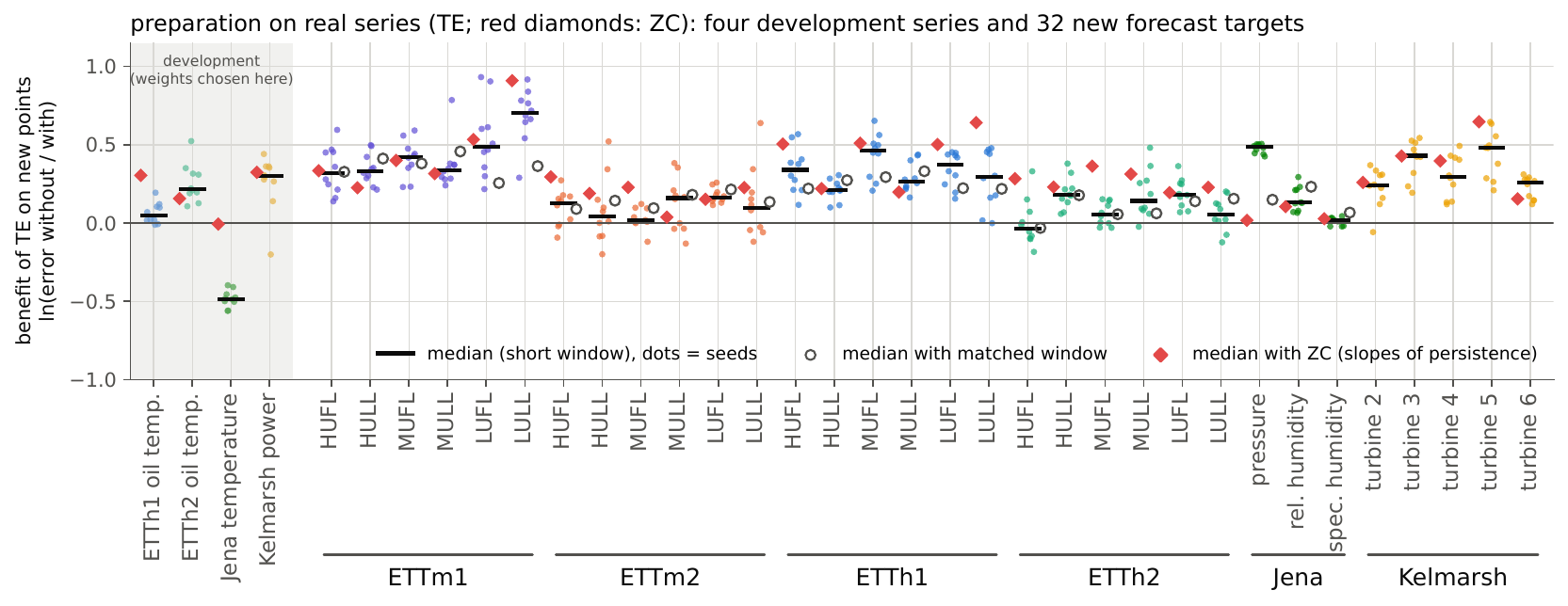}
\caption{Real series (protocol P6). Benefit of TE on the new points, $\ln$(error without / with), for a residual network (persistence plus a learned correction), online forecasting; dots = seeds, horizontal lines = medians with the short input window; open circles = medians with a window matched to the delay suggested by mutual information (not computed for the turbines). ETTh and ETTm: Electricity Transformer data sampled hourly and every 15 minutes, transformers 1 and 2; HUFL, HULL, MUFL, MULL, LUFL, LULL are the high, middle and low useful and useless loads of a transformer. Red diamonds: median benefit of ZC, the slopes of persistence imposed at the same points with the same weight. Left (grey): the four development series used to develop the protocol (the weight was chosen on the oil temperature of the second transformer). Right: 32 new forecast targets with the weight fixed beforehand. Errors relative to persistence: Supplementary information, Fig.~S4.}
\label{fig:real}
\end{figure*}

Four development series (oil temperature of two electricity transformers, air temperature at Jena, power of a wind turbine at Kelmarsh) were used to develop the protocol, and the weight was chosen on the oil temperature of the second transformer (hourly and 15-minute); it was then applied, unchanged, to 32 targets never used before: the six loads of the same transformers, sampled hourly and every 15 minutes, pressure and humidities at Jena, and five more turbines. Preparation lowered the error on new points in 31 of the 32, with a median reduction of 22\% (Fig.~\ref{fig:real}). The targets are not independent (each load appears at two samplings, the turbines share a site); the median benefit is positive in each of the four sources (the two transformers, Jena, Kelmarsh), the units that can be taken as independent; this is the primary inference, and with four units it is weak (4 of 4, one-sided sign test $p = 0.06$). Counts over targets are descriptive. The test concerns the effect of preparation on a given learner, not the quality of the forecast: an online linear forecaster on the same inputs beats the prepared network on 19 targets, and preparation brings the network close to it. Weights, the history of the protocol and all per-target numbers are in the Supplementary information (S2, S6).

Two controls say where the gain comes from. Keeping the learner's correction flat outside the data (ZC, same points and weight) does as well: TE beats it in only 12 of 32 targets. On these series the gain comes mostly from shaping the learner beyond its experience, so that the correction cannot vary arbitrarily where no data constrain it; persistence is a prior rather than knowledge extracted from the data, and here it is as valid as the slopes of a one-month regression. The second control, the hybrid learner of Sect.~\ref{sec:changeoflaw} (Supplementary information, S8), is worse than the residual network in 25 of 32 targets, by large factors where the level drifts with the seasons: the regression errs on the levels, an error of order zero, while preparation transfers only slopes.

Whether the estimated slopes add to this shaping depends on their validity where the new points arrive. Fitting the same regression on the new points alone, after the fact, the distance of the first-month slopes from it orders the benefit of TE (rank correlation $-0.72$): the slopes do not drift with time in general, they fail at the new points. One development series shows the relativity condition: on the air temperature at Jena preparation raises the error, because the unconstrained network already beats a linear autoregression.

Hourly series are sampled finely, so the map is close to the identity, where persistence is a good prior. Forecasting 1 to 12 hours ahead from all hourly pairs, the advantage of the flat extension over the estimated slopes shrinks as the step grows but does not clearly reverse: at 12 hours the log ratio of the errors (flat over estimated slopes) is $-0.14$, $0.00$ and $+0.02$ on the three hourly development series (Supplementary information, S9).

\paragraph{A real system far from the identity.} To test the slopes where the map departs from persistence, we used a physical double pendulum (protocol P7; both angles tracked on video at 500 Hz, three trials of the same apparatus~\cite{Myers2020,Myers2020data}). Damping lowers the energy steadily, which orders the states into bands from small oscillations to full chaos; the experience is one band of one trial, the new data a higher band of another trial: the same law, in a region never seen (map step 20 ms, 60 pairs of bands and trials, ten seeds; the states lie on a torus in the sine and cosine coordinates, so the slopes are imposed along it; S9). The slopes estimated from the calm data beat those of persistence in all 60 conditions, for the residual and for the direct network (median log ratio of the readiness losses $+1.03$ and $+0.93$): where the map is far from the identity, knowledge of the slopes matters. Preparation, however, gains little over the unaided learner (from $-1.3$ to $+0.16$): it helps only from the band of small oscillations, and harms when the experience is already chaotic and covers most of the states visited later, as on a whole attractor (S8); the direct network, which extrapolates worse, gains slightly more.

%% file: sections/10_discussion.tex
\section{Discussion}\label{sec:discussion}

\paragraph{The mechanism.} The experiments order the benefit by how much of the tangent map is known and how valid it is where the system arrives: a single number, the largest stretching, which an earlier attempt targeted~\cite{Benati2025}, gives little; the whole linearisation gives much; curvature extends the reach when it can be estimated; wrong or degraded slopes harm in proportion. Part of the benefit, however, comes from shaping the learner beyond its data rather than from the knowledge imposed (Sects.~\ref{sec:changeoflaw} and~\ref{sec:real}).

\paragraph{What the adjacent-possible view adds.} The descriptive formalisations of the adjacent possible say what is one step away; a learner needs to know also whether what it learned still holds there, compared with what it would do on its own. A probabilistic reading is instructive: for a Gaussian process, the maximum-entropy distribution over functions with a given covariance~\cite{Jaynes1957,Rasmussen2006}, conditioning also on derivatives~\cite{Solak2003} narrows the uncertainty in a band beyond the data, narrower as the derivatives become uncertain. The valid adjacent possible plays the role of that band for a learner that is not Gaussian, with a comparison of errors in place of the posterior variance.

\paragraph{Relation to existing methods.} Each ingredient has antecedents. For the knowledge and its reach: local linear prediction of chaotic series~\cite{Farmer1987,Casdagli1989} and the linear regime of perturbations in predictability studies~\cite{Lacarra1988,Nese1989,Gilmour2001}. For the action, derivative constraints: Jacobian regularisation~\cite{Rifai2011,Hoffman2019}, also of learned dynamics~\cite{Pan2018}; matching derivatives to invariances or to a teacher~\cite{Simard1992,Czarnecki2017,Srinivas2018}; controlling the slope of a network~\cite{Johansson2022} or its Lyapunov exponents~\cite{Engelken2023}; training on points around the data~\cite{Chapelle2000}; constraints where no data exist, at collocation points~\cite{Raissi2019}, on a shell outside the attractor~\cite{Li2022} or off the supervised states~\cite{Kang2026,Park2024}; gradient penalties near the data in generative models~\cite{Gulrajani2017,Kodali2017}. For the release, detectors of drift~\cite{Bifet2007}; for the learner, the analysis of how networks extrapolate outside the data~\cite{Xu2021}. Meta-learning~\cite{Finn2017} reaches readiness by another route, shaping the learner across tasks rather than beyond its own data. Model-based reinforcement learning asks where a learned dynamics can be trusted, and limits its use there through uncertainty penalties, ensembles or short rollouts~\cite{Chua2018,Janner2019,Yu2020}; surrogate modelling, likewise, delimits a domain of validity. Collocation points, shells outside the attractor and vicinal points are placements too, chosen for other purposes. To our knowledge none of these asks where, relative to the data, the tangent dynamics must be shaped to prepare for a regime shift, nor when the shaping must stop. An architecture that extrapolates well by construction, the residual network, is our main learner: preparation still lowers its error several times, so the architectural route and the constraint add up.

\paragraph{Limits.} The networks are small, and the synthetic systems three-dimensional except Lorenz-96~\cite{Lorenz1996}. There, on the direct network of Sect.~\ref{sec:decides} (width 50, one probe per batch), the benefit falls with the dimension, from $+2.7$ with 10 variables to none with 80, with the weight chosen on separate seeds for each dimension, although the slopes remain valid; neither a longer jump, nor imposing them along three directions only, nor placing the probes where the new data will arrive restores it. With layers of width 200 and eight probes per batch it returns ($+2.4$ with 40 variables and $+1.0$ with 80, 10 of 10 seeds in both; width alone $+2.0$ with 40, in 7 of 10 seeds; eight probes alone $+0.6$; Supplementary information, S9): here the learner and the number of probes had to grow with the dimension. The thresholds depend on the network; the estimate computed before the change orders the benefit but gives its sign only at the extremes, where most of the benefit is at stake. On a whole attractor the transverse slopes are undetermined, and along a chaotic trajectory with the law fixed there is nothing left to prepare: once the experience covers the attractor the adjacent shell is empty (Supplementary information, S8). On the forecasting series the gain does not require the estimated slopes, and which of the two priors wins could not be told from the calm data (Supplementary information, S7); on the double pendulum they matter, but preparation gains little over a learner that already extrapolates well. Slow drifts are not prepared, the Validity Switch misses mild changes of law and depends on the sampling step, and the dynamical gains hold over a few steps.

\paragraph{Open scenarios.} Estimating transverse slopes on attractors, from the vector field or from several trajectories, would lift the main limit. The same questions arise for paradigm shifts in real systems, for catastrophic forgetting~\cite{Robins1995,McClelland1995} and for continual learning~\cite{Aljundi2019,Arani2022}, where the distinction between a new region and a new law decides whether to prepare or to release.

%% file: sections/11_conclusion.tex
\section{Conclusion}\label{sec:conclusion}

A learner can be prepared for new data by giving it, in the region just beyond its experience, a tangent map closer to the true one than its own, provided the knowledge acquired on the visited states is still valid there, relative to what the learner would do on its own, and the system changes on a time scale not much longer than the learner's recovery. How far that knowledge reaches is a property of the system, set by the stretching its dynamics accumulates over the prediction horizon, and where it pays most can be ranked before the change from the learner's own data. When the law changes, the error is of order zero and preparation cannot lower it: the learner must recognise the change and release its prior. Defined in this way, the adjacent possible ceases to be only a description of where novelties come from and becomes a rule for how a learner can meet them.